\documentclass[10pt,letterpaper,twocolumn]{article}

\usepackage[top=0.75in,bottom=0.85in,left=0.72in,right=0.72in,columnsep=0.25in]{geometry}
\usepackage{times}
\usepackage{microtype}
\usepackage[hyphens]{url}
\usepackage{graphicx}
\usepackage[round]{natbib}
\usepackage{caption}
\usepackage{booktabs}
\usepackage{amsmath}
\usepackage{amssymb}
\usepackage{amsthm}
\usepackage[hidelinks]{hyperref}

\renewenvironment{abstract}{\centerline{\normalsize\bfseries Abstract}\vspace{0.4em}\small\noindent}{\par\vspace{0.6em}}

\newtheorem{theorem}{Theorem}
\newtheorem{proposition}{Proposition}
\newtheorem{corollary}{Corollary}
\newtheorem{example}{Example}

\newcommand{\REC}{\mathrm{REC}}
\newcommand{\DEC}{\mathrm{DEC}}

\newcommand{\FIR}{\mathrm{FIR}}
\newcommand{\TV}{\mathrm{TV}}

\makeatletter
\newcommand{\startappendixtoc}{%
  \setcounter{tocdepth}{2}%
  \let\old@addcontentsline\addcontentsline
  \renewcommand{\addcontentsline}[3]{%
    \def\tmp@ext{##1}%
    \def\tmp@toc{toc}%
    \ifx\tmp@ext\tmp@toc
      \old@addcontentsline{atoc}{##2}{##3}%
    \else
      \old@addcontentsline{##1}{##2}{##3}%
    \fi
  }%
}
\newcommand{\printappendixtoc}{%
  \begingroup
  \small
  \noindent\rule{\textwidth}{0.6pt}\vspace{0.35em}\par
  \noindent{\large\bfseries Appendix Contents}\vspace{0.35em}\par
  \@starttoc{atoc}%
  \vspace{0.25em}\noindent\rule{\textwidth}{0.6pt}\par
  \endgroup
}
\makeatother

\title{\Large\bfseries Beyond Pooled Corruption Scores: A Frozen-Support Audit for Offline Reinforcement Learning}
\author{
  \textbf{Yi Liu}\\[0.25em]
  University of Science and Technology of China\\
  scnuliuyi@mail.ustc.edu.cn
}
\date{}

\begin{document}
\maketitle

\begin{abstract}
Corruption-robust offline reinforcement learning is commonly evaluated by policy return or pooled corruption ranking. These summaries do not reveal where a method intervenes relative to behavior support. This matters because rare clean transitions provide state-action coverage, while corruption in dense regions can be easy to fit and receive little suppression. We introduce frozen-support auditing, a controlled protocol that estimates behavior support before corruption, holds the perturbation multiset fixed, and measures rare-clean false intervention, dense-corrupt recall, and support-matched ranking. Across three datasets from the Datasets for Deep Data-Driven Reinforcement Learning (D4RL) benchmark, moving reward corruption toward dense support increases pooled area under the receiver operating characteristic curve (AUC) in all nine paired task--corruption units while decreasing dense-corrupt recall in all nine. With scores calibrated separately in each placement arm, recall falls by 5.0 percentage points at a fixed 10\% rare-clean false-intervention rate. The dense-corrupt miss persists across intervention budgets, a cross-fitted behavior-likelihood support estimator, and support-preserving action corruption. Huber attenuation in robust implicit Q-learning (RIQL) and reward Gaussian attenuation in Robust Decision Transformer (RDT) exhibit the same allocation imbalance. A calibration decomposition isolates an additional rare-clean cost from arm-specific normalization, while Bellman probes connect rare-clean removal to coverage loss and dense-corrupt retention to bias. Frozen-support auditing turns corruption evaluation from a pooled ranking test into a coverage-aware operating-point analysis.
\end{abstract}

\noindent\textbf{Code} --- \url{https://github.com/YiLiu-EkLau/OfflineRLAudit}\par\vspace{0.5em}

\section{Introduction}

Corruption-robust offline reinforcement learning (RL) benchmarks typically control the corruption rate and magnitude, then compare policy return or pooled corruption scores \citep{zhang2022corruption,yang2024riql,yang2024tracer,xu2025rdt,liu2025adg}. This evaluation leaves a consequential variable unresolved: where corruption lies relative to behavior support. Two methods with the same pooled area under the receiver operating characteristic (ROC) curve (AUC) can allocate intervention to different parts of the fixed dataset, and a change in support placement can improve global ranking while worsening the operating point that protects useful evidence.

Behavior support has a sequential consequence in offline RL. A rare clean transition may be the only evidence for an action or successor direction needed by the learned policy \citep{levine2020offline}; a dense corrupt transition is surrounded by enough similar data to be fitted with a small residual or uncertainty. A scalar response can consequently spend intervention on scarce clean coverage and leave well-supported corruption active. We call the resulting ambiguity \emph{support-corruption confounding}. It is not identified by a pooled ranking statistic because ranking averages over support regions and does not specify an intervention budget.

\begin{figure*}[t]
\centering
\includegraphics[width=\textwidth]{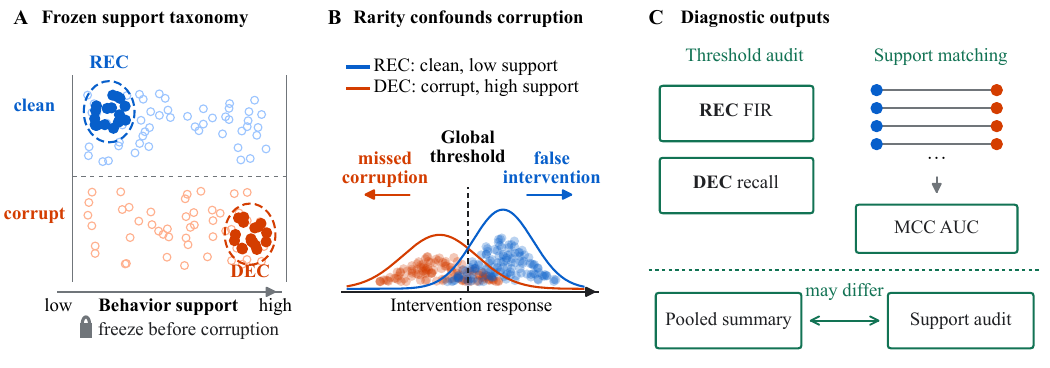}
\caption{Frozen-support audit. (A) REC and DEC are defined for evaluation using behavior support estimated before corruption. (B) A common response threshold can intervene on REC while missing DEC. (C) REC false-intervention rate, DEC recall, and MCC AUC measure cohort behavior left unspecified by pooled AUC and policy return.}
\label{fig:mechanism}
\end{figure*}

We introduce a paired benchmark that makes this ambiguity measurable. Behavior support is estimated on a clean source batch and frozen before controlled corruption. The same perturbation multiset is assigned either globally at random or toward dense support, changing placement without changing its values. The audit tracks a rarity-enriched clean cohort (REC) and a density-enriched corrupt cohort (DEC), reporting REC false-intervention rate (FIR) and DEC intervention recall across budgets. Matched critical-cohort (MCC) AUC compares REC and DEC matched on frozen support. Figure~\ref{fig:mechanism} summarizes the protocol.

The paired experiment exposes a stable reversal. Moving reward corruption toward dense support raises pooled AUC yet reduces DEC recall in every paired task--corruption unit; with scores calibrated within each placement arm and REC FIR at .10, the recall loss averages 5.0 percentage points. The reversal spans operating budgets and behavior-support estimators. Support-preserving action corruption reproduces the dense miss. Audits of Huber attenuation in robust implicit Q-learning (RIQL) and reward Gaussian attenuation in Robust Decision Transformer (RDT) recover the same allocation imbalance in published robust mechanisms.

Our contributions are threefold:
\begin{itemize}
\item We introduce a frozen-support audit for corruption-robust offline RL. Freezing behavior support before corruption and reusing the same perturbation values across placements make intervention allocation measurable under controlled changes in corruption location.
\item We view robustness through the preservation of rare clean evidence and suppression of dense corruption. Our theory characterizes distinguishability at common support and links intervention errors to coverage and bias in Bellman regression. A calibration decomposition separates placement from normalization drift.
\item We measure this allocation using REC FIR, DEC recall, and support-matched MCC AUC. Across three tasks from the Datasets for Deep Data-Driven Reinforcement Learning (D4RL) benchmark, dense reward placement raises pooled AUC yet lowers DEC recall in all nine paired task--corruption units, revealing an operating-point reversal hidden by pooled ranking.
\end{itemize}

\section{Related Work}

\paragraph{Robust learning from corrupted offline data.}
Theory for corruption-robust offline RL studies adversarially corrupted batches under coverage assumptions \citep{zhang2022corruption,ye2023general}, including exact recovery with heavy-tailed rewards under an action-gap condition \citep{chen2024exact} and corrupted preference feedback in offline reinforcement learning from human feedback (RLHF) \citep{mandal2025rlhf}. RIQL combines Huber critic losses, a lower critic quantile, and supervised policy extraction \citep{yang2024riql}. Robust variational Bayesian inference for offline RL (TRACER) regulates losses with value uncertainty \citep{yang2024tracer}; RDT combines embedding dropout, Gaussian-weighted sequence losses, and iterative correction \citep{xu2025rdt}; Ambient Diffusion-Guided Dataset Recovery (ADG) identifies and repairs corrupted data with diffusion models \citep{liu2025adg}. Sharpness-aware optimization has also been applied to implicit Q-learning (IQL) and RIQL under random and adversarial corruption \citep{xu2026sam}. Uncertainty Weighted Actor-Critic (UWAC) downweights uncertain out-of-distribution transitions in standard offline RL \citep{wu2021uwac}. These works optimize policy robustness or data recovery under corruption. Frozen-support auditing addresses the evaluation question of which clean and corrupt regions receive the resulting sample-level intervention.

\paragraph{Hard clean examples under noisy labels.}
Noisy-label methods often select small-loss samples as likely clean. The selection may favor easy classes and reject clean examples from hard classes \citep{karim2022unicon}; discrepancy-based selection retains hard clean examples \citep{xia2023hardclean}. Offline RL adds behavior support and Bellman coverage: discarding one rare transition can remove an action or successor direction from the fixed batch. REC and DEC measure intervention on these two parts of the batch.

\paragraph{Rare normal points in anomaly detection.}
Distance- and density-based outlier scores depend on neighborhood scale and local density \citep{ramaswamy2000outliers,breunig2000lof}. Rare normal observations can consequently receive high anomaly scores. Our contribution is the offline-RL consequence: rare clean transitions provide state-action coverage, corruption placement can be varied while its values are held fixed, and operating errors are audited after freezing and matching behavior support.

\paragraph{Coverage in offline RL.}
Offline RL performance depends on coverage of the actions and trajectories needed by the learned policy \citep{fujimoto2019offpolicy,kumar2020cql,kostrikov2022iql}. Imperfect reward labels create a bias--sample-complexity trade-off when additional data are retained \citep{yu2022unlabeled}. Coverage attacks exploit rare sequence patterns to amplify estimation error \citep{zhou2025coverage}. Our construction places clean evidence in scarce regions and corruption in dense regions, exposing the two sides of this trade-off.

\paragraph{Conditional ROC analysis.}
Pooled ROC curves average across heterogeneous populations and can conceal behavior at a required threshold \citep{fawcett2006roc,hand2009auc}. Covariate-specific and covariate-adjusted ROC analysis condition or standardize marker accuracy over observed covariates \citep{janes2009adjusting,janes2009accommodating}. The frozen-support audit supplies the ordering required by a corruption benchmark: measure support before perturbation, verify cohort placement, and report REC and DEC operating errors. MCC AUC adds a support-adjusted ranking summary.

These literatures supply robust learners, density-aware anomaly scores, and covariate-adjusted accuracy measures. Frozen-support auditing joins them in a sequential-data protocol with three new ingredients: pre-corruption support, paired placement of an identical perturbation multiset, and cohort operating points tied to clean coverage and retained corruption.

\section{Frozen-Support Audit}

Let $D^0=\{x_i\}_{i=1}^n$ be a clean offline batch with $x_i=(s_i,a_i,r_i,s'_i)$. A corruption operator produces $D^c$ and an indicator $Y_i\in\{0,1\}$ available to the benchmark. Before corruption, we fit a rarity coordinate $U_i=U(s_i,a_i;D^0)$, with larger values denoting lower behavior support. Cohort assignments retain this value after reward or action perturbations.

REC is a clean audit sample drawn from an upper-rarity candidate pool. DEC consists of corrupted samples placed in a lower-rarity candidate pool. The main candidate pools overlap to provide common support for MCC matching. A sensitivity analysis uses separated thresholds $\tau_D<\tau_R$.

For an intervention response, the audit records
\begin{align}
\FIR_{\REC}(\phi)&=\mathbb E[\phi(X)\mid X\in\REC],\\
\mathrm{Rec}_{\DEC}(\phi)&=\mathbb E[\phi(X)\mid X\in\DEC].
\end{align}
where $\mathrm{Rec}$ denotes intervention recall, $X$ is a transition, and $\phi(X)\in[0,1]$ its intervention strength, from none to full.
For a scalar score, $\phi$ is an upper-tail rule fitted on the full batch. We evaluate budgets from 1\% to 30\% and randomize uniformly within a boundary tie so that each budget is exact. The primary output is the REC-FIR/DEC-recall frontier: DEC recall is compared at a fixed rare-clean intervention rate. The critical error $E_{\mathrm{crit}}=\FIR_{\REC}+1-\mathrm{Rec}_{\DEC}$ is a compact allocation summary.

\paragraph{Matching and placement.}
We greedily form no-replacement REC--DEC pairs using only frozen $U$ and cohort identity, subject to a maximum support gap. MCC AUC uses the retained matched cohorts. Within-pair concordance gives an exact paired comparison. Fixed-FIR recall uses the full REC and DEC cohorts. For the paired reward-placement control, each corruption seed produces one perturbation multiset, which the dense arm assigns to dense candidates and the random arm assigns globally at random. This comparison therefore changes placement, not perturbation magnitude.

\paragraph{Support and response estimates.}
The primary rarity coordinate is the 21st non-self-neighbor log distance after a fixed eight-dimensional Gaussian projection of standardized state-action features from clean $D^0$. The projection matrix is orthonormalized by QR factorization. We refer to this $k$-nearest-neighbor ($k$NN) estimate as projected $k$NN and freeze it before corruption. An alternative is the negative log-likelihood (NLL), $-\log\pi_b(a\mid s)$, from a diagonal Gaussian behavior model with two 128-unit layers using sigmoid linear unit (SiLU) activations. Three-fold cross-fitting scores every transition with a model trained on the other folds; log standard deviations are clipped to $[-5,2]$. Neither support estimator uses corruption labels or perturbation locations. We fit a reward predictor by cross-fitting and use absolute reward residual as the raw score. The main conditional score converts residuals to empirical ranks within ten frozen-support bins in each observed arm. Controls fit this calibration on clean $D^0$ or share it across the paired arms to separate placement from calibration at a fixed intervention budget. RIQL responses are read from trained checkpoints.

\paragraph{Validity checks.}
A cell must keep at least 60\% of DEC at or below the batch-median rarity (dense preservation), retain 30 or more samples per matched cohort, and keep support-only matched AUC within .15 of chance. For action corruption, this check re-estimates rarity on the corrupted batch, while cohorts and default matching keep the frozen coordinate. The main sweep uses a .02 normalized-rarity caliper; a .0025 balance audit tests stricter matching. Placement, detector fitting, and policy training use independent random streams.

\section{Diagnostic Guarantees and Learning Mechanism}

Let $y=0$ denote REC and $y=1$ DEC. After score fitting, $Z$ contains the observable intervention evidence and excludes corruption labels, cohort identity, and clean counterfactuals. Write
\begin{equation}
P_y(du,dz)=M_y(du)K_y^u(dz),
\end{equation}
where $P_y$ is the joint law of $(U,Z)$ in cohort $y$, $M_y$ its support marginal, and $K_y^u$ the law of $Z$ at $U=u$. For a target support marginal $Q\ll M_0,M_1$, define $P_y^Q(du,dz)=Q(du)K_y^u(dz)$.

\begin{theorem}[Support-standardized intervention bound]\label{thm:tv}
For every randomized $\phi:(U,Z)\mapsto[0,1]$ whose auxiliary randomization is independent of cohort identity,
\begin{align}
\mathrm{Rec}_{\DEC}^{Q}(\phi)-\FIR_{\REC}^{Q}(\phi)
&\leq\TV(P_1^Q,P_0^Q),\nonumber\\
\TV(P_1^Q,P_0^Q)
&\leq\mathbb E_{U\sim Q}\TV(K_1^U,K_0^U).
\end{align}
where the superscript $Q$ denotes rates under $P_y^Q$ and $\TV$ is total variation distance.
Consequently, $E_{\mathrm{crit}}^Q(\phi)\geq1-\TV(P_1^Q,P_0^Q)$.
\end{theorem}
The first inequality is the variational characterization of total variation; conditioning on the common $U$ marginal gives the second.

\begin{corollary}[Raw-metric marginal-shift bridge]\label{cor:bridge}
The unstandardized rates satisfy
\begin{equation}
G(\phi)\leq \TV(P_1^Q,P_0^Q)+\TV(M_1,Q)+\TV(M_0,Q),
\end{equation}
where $G(\phi)=\mathrm{Rec}_{\DEC}(\phi)-\FIR_{\REC}(\phi)$.
\end{corollary}
Add and subtract the two support-standardized expectations. Each outer difference is bounded by the corresponding support-marginal TV distance, and the middle difference follows from Theorem~\ref{thm:tv}. Matched metrics characterize conditional distinguishability; the global frontier also records allocation across support regions.

\begin{example}[High AUC can hide critical errors]\label{ex:auc}
For $0<\epsilon<1/2$, assign scores $3/1$ to proportions $1-\epsilon/\epsilon$ of corrupt samples and scores $0/2$ to proportions $1-\epsilon/\epsilon$ of clean samples. Let REC and DEC be the clean and corrupt minority groups. Corruption AUC is $1-\epsilon^2$, yet a threshold between 1 and 2 selects every REC and no DEC. Pooled AUC therefore does not determine the critical operating point.
\end{example}

Consider one-step Bellman regression with orthonormal rare and dense features and $n_R$ rare clean, $n_D$ dense clean, and $n_C$ dense corrupt samples. Targets have independent zero-mean noise with variance $\sigma^2$; corrupt dense targets also have shift $\Delta$. Intervention deletes fractions $\alpha$ of rare clean and $\beta$ of dense corrupt samples independently of target noise.

\begin{theorem}[Exact coverage--bias risk]\label{thm:risk}
For positive integer retained counts, ordinary least squares satisfies
\begin{equation}
\mathbb E\|\widehat\theta-\theta\|_2^2
=\frac{\sigma^2}{m_R}+\frac{\sigma^2}{m_D}
+\Delta^2\left(\frac{m_C}{m_D}\right)^2,
\end{equation}
where $\theta$ is the clean coefficient vector and $\widehat\theta$ its estimate. The retained counts are $m_R=(1-\alpha)n_R$, $m_C=(1-\beta)n_C$, and $m_D=n_D+m_C$.
\end{theorem}

Orthogonality makes each estimate a sample mean. REC removal increases the rare variance/coverage term, while each missed DEC retains dense bias. The Bellman probes measure the first effect on learned features and record the retained corruption displacement for the second.

Calibration obeys the identity
\begin{equation}
\begin{aligned}
&T_b(P_D,c_D)-T_b(P_R,c_R)\\
&=\bigl[T_b(P_D,c_*)-T_b(P_R,c_*)\bigr]\\
&\quad+\bigl[T_b(P_D,c_D)-T_b(P_D,c_*)\bigr]\\
&\quad-\bigl[T_b(P_R,c_R)-T_b(P_R,c_*)\bigr],
\end{aligned}
\end{equation}
where $P_R,P_D$ are the joint laws of raw scores, support, and cohort labels under random and dense placement; $c_R,c_D$ are fitted calibration maps; $c_*$ is a common map; and $T_b$ is a cohort rate at budget $b$. The brackets separate placement under common calibration from arm-specific calibration changes.

MCC isolates the selected scalar support coordinate. The following result gives its effect on pairwise ranking.

\begin{proposition}[Caliper cancellation]\label{prop:caliper}
Suppose a score decomposes as $S=h(U)+G$, where $h$ is $L$-Lipschitz, and every REC--DEC pair satisfies $|U_1-U_0|\leq\delta$. Let $C_S$ and $C_G$ denote their tie-corrected pairwise concordances. Then
\begin{equation}
|C_S-C_G|\leq \Pr(|G_1-G_0|\leq L\delta),
\end{equation}
where subscripts $1$ and $0$ identify the DEC and REC members of a matched pair.
For exact matching, $C_S=C_G$.
\end{proposition}
If $|G_1-G_0|>L\delta$, support cannot change the paired ordering. Within-pair concordance supplies the exact paired statistic; MCC AUC additionally compares samples across pairs.

The cohort rates are also stable to an estimated support coordinate away from the cohort boundaries.
\begin{proposition}[Support-estimator stability]\label{prop:plugin}
Let an oracle cohort $A_j$ have mass at least $p_j$ and threshold $\tau_j$. Suppose $\|\widehat U-U\|_\infty\leq r$, $|\widehat\tau_j-\tau_j|\leq q$, and $\Pr(|U-\tau_j|\leq t)\leq C_jt^{\kappa_j}$. With $w=r+q$ and $C_jw^{\kappa_j}<p_j$, every fixed $\phi\in[0,1]$ satisfies
\begin{equation}
\left|\mathbb E[\phi\mid\widehat A_j]-\mathbb E[\phi\mid A_j]\right|
\leq \frac{2C_jw^{\kappa_j}}{p_j},
\end{equation}
where $\widehat A_j$ uses the same cohort rule with $\widehat U,\widehat\tau_j$ in place of $U,\tau_j$.
\end{proposition}
Membership can change only inside the width-$w$ threshold band. Bounding the replaced mass and the conditional-mean normalization gives the two terms above. The result links support-coordinate error to the separated-threshold and observed-batch support experiments.

\section{Experiments}

\begin{table*}[!t]
\centering
\small
\setlength{\tabcolsep}{1.0mm}
\begin{tabular*}{\textwidth}{@{\extracolsep{\fill}}lrrrrrrr@{}}
\toprule
& \multicolumn{3}{c}{Global 12\% budget} & \multicolumn{4}{c}{$\Delta$ DEC recall at fixed REC FIR}\\
\cmidrule(lr){2-4}\cmidrule(lr){5-8}
Setting & $\Delta$ AUC & $\Delta$ FIR & $\Delta$ recall & .05 & .10 & .20 & .25\\
\midrule
Reward / HalfCheetah & +0.95 & +0.20 & $-$0.87 & $-$0.77 & $-$1.34 & $-$1.72 & $-$1.55\\
Reward / Hopper & +1.16 & +1.83 & $-$4.25 & $-$12.71 & $-$8.16 & $-$3.82 & $-$2.79\\
Reward / Walker2d & +2.44 & +1.04 & $-$3.33 & $-$9.39 & $-$5.52 & $-$2.57 & $-$1.92\\
\midrule
Reward / mean & +1.52 & +1.02 & $-$2.82 & $-$7.62 & $-$5.01 & $-$2.70 & $-$2.09\\
Action / mean & +0.46 & $-$0.03 & $-$1.42 & $-$1.32 & $-$1.40 & $-$1.07 & $-$0.80\\
\bottomrule
\end{tabular*}
\caption{Headline placement effects with projected $k$NN support, in percentage points (dense minus random). Environment rows average three paired corruption realizations; mean rows average all nine task--corruption units. Reward placement raises pooled AUC and lowers DEC recall in every pair. Action placement also lowers DEC recall in all nine. Fixed-FIR columns evaluate equal rare-clean intervention cost.}
\label{tab:placement}
\end{table*}

\paragraph{Setup.}
We use the medium datasets of HalfCheetah, Hopper, and Walker2d from D4RL \citep{fu2020d4rl}. Placement diagnostics use indexed batches of 100,000 transitions; the RIQL and weighted-IQL audits use the full medium datasets. The reward experiment perturbs 12\% of transitions by $\pm0.1$ reward standard deviations plus Gaussian noise of $0.05$ reward standard deviations, reusing the same multiset in both arms. In each diagnostic batch, REC contains 8,000 clean transitions. DEC contains 12,000 transitions in the dense arm and averages 8,974 in the random arm. REC candidates lie above the 0.55 rarity quantile and DEC candidates below the 0.75 quantile; strict sensitivity separates these pools.

Each task uses three corruption seeds and three detector fits. Detector repeats share a paired random/dense corruption realization and are averaged within each task--corruption unit. Scores use three-fold cross-fitting, 10 detector epochs, and ten conditioning bins. Every evaluated cell passes the protocol gates. Interventions use the global top-12\% response threshold unless stated otherwise. Intervals summarize placement variation over the nine paired task--corruption units; environment-specific and leave-one-environment-out effects report cross-task consistency.

\paragraph{Pooled-score and operating-point reversal.}
At the global 12\% budget, dense reward placement raises pooled AUC while lowering DEC recall in all nine paired corruption placements (Table~\ref{tab:placement}). With arm-wise conditional calibration and REC FIR fixed at .10, DEC recall falls by 5.01 percentage points; the difference remains negative at every tested FIR. The magnitude varies across environments, but pooled AUC favors the dense arm in each environment while the equal-cost frontier favors the random arm. The same perturbation values appear in both arms, so the evaluation changes when their association with support changes.

At the 12\% budget, arm-wise normalization increases REC intervention and amplifies the DEC-recall loss. Shared and clean-frozen calibration both remove the FIR increase while retaining the dense miss in eight of nine pairs (Table~\ref{tab:calibration}). The calibration identity therefore separates an added rare-clean cost from the placement effect that survives a common calibration map.

\begin{table}[!t]
\centering
\small
\setlength{\tabcolsep}{1.6mm}
\begin{tabular}{@{}lrrr@{}}
\toprule
Response calibration & $\Delta$ AUC & $\Delta$ FIR & $\Delta$ DEC recall\\
\midrule
Arm-wise conditional & +1.52 & +1.02 & $-$2.82\\
Shared conditional & +1.92 & $-$0.48 & $-$0.62\\
Clean-frozen conditional & +2.72 & $-$0.59 & $-$0.60\\
Raw residual & $-$1.13 & $-$0.27 & $-$0.52\\
\bottomrule
\end{tabular}
\caption{Calibration decomposition at the 12\% budget, in percentage points. Common calibration removes the REC-side increase and retains the placement-driven DEC miss.}
\label{tab:calibration}
\end{table}

\paragraph{Action corruption.}
For each selected action, we query its 32 nearest dense-pool states after clean-data coordinate standardization, exclude the transition itself, choose the remaining locally observed action with greatest squared action distance, and interpolate toward it by $0.15$. A predeclared preservation sweep selects the strength before response fitting; all 54 diagnostic fits pass, with task-level dense preservation $.68$--$.70$. Density-enriched placement lowers DEC recall of conditional action NLL and raises critical error in all nine paired units. The recall loss persists across the tested intervention budgets and fixed-FIR points. Refitting the matching coordinate on the corrupted batch retains thousands of matched pairs and passes every protocol gate; Appendix~\ref{sec:component-details} reports coordinate agreement and matching detail.

Reward and action experiments alter different response channels. Reward placement changes the target fitted by the cross-fitted reward model. Action placement changes the observed action while keeping it inside a locally observed dense neighborhood, and conditional action NLL supplies the response. Their shared DEC-recall direction identifies support placement as the common evaluation variable rather than a property of one residual definition.

\begin{figure*}[!t]
\centering
\includegraphics[width=.98\textwidth]{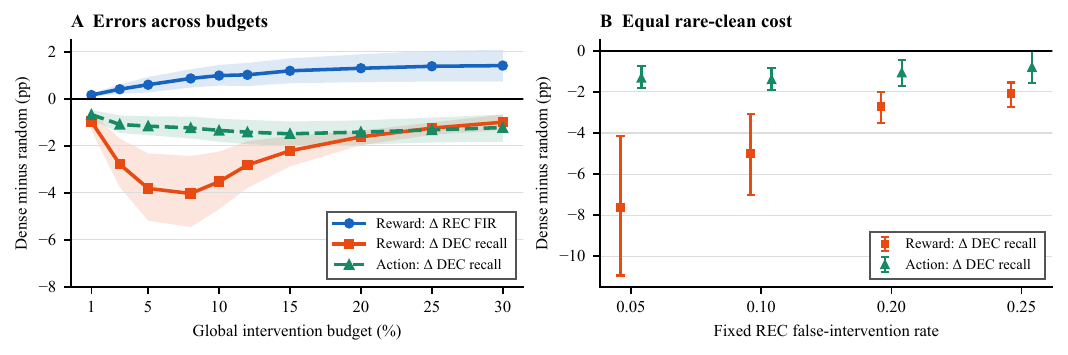}
\caption{The placement reversal spans operating points. Curves and fixed-FIR comparisons show dense minus random placement; bands and intervals are 95\% cluster-bootstrap confidence intervals over the nine paired corruption placements. Dense reward placement raises REC cost and lowers DEC recall across global budgets. With arm-wise conditional calibration, both reward and action placement lower DEC recall at equal REC cost.}
\label{fig:frontier}
\end{figure*}

The two views in Figure~\ref{fig:frontier} hold different resources fixed. A global budget fixes the number of interventions, whereas fixed FIR moves each arm's threshold until rare-clean cost is equal. Both comparisons favor the random arm under arm-wise conditional calibration. Their agreement shows that the DEC-recall loss persists when intervention cost is controlled globally or within REC, and across budgets beyond the known corruption rate.

\paragraph{Published-method suppression.}
We train RIQL \citep{yang2024riql} for one million updates with three training seeds on reward-corrupted Hopper data. For temporal-difference (TD) residual $r$ and Huber transition $\beta_H=1$, let $g_2(r)=r/\beta_H$ be the quadratic-gradient baseline with matched inlier curvature, and $g_H(r)=\operatorname{clip}(g_2(r),-1,1)$. We measure clipping activation, relative attenuation $1-|g_H(r)|/|g_2(r)|$, absolute reduction $|g_2(r)|-|g_H(r)|$, and the corresponding final-layer gradient attenuation. Relative attenuation is zero at $r=0$. These quantities measure suppression relative to the unbounded quadratic objective; absolute TD is retained only as a response baseline.

\begin{table}[!t]
\centering
\scriptsize
\setlength{\tabcolsep}{.45mm}
\begin{tabular}{@{}lrrrrr@{}}
\toprule
Quantity & AUC & FIR & Recall & MCC & Rec@.10\\
\midrule
Relative attenuation & .484 (.005) & .161 (.011) & .094 (.009) & .501 (.001) & .046 (.008)\\
Final-layer attn. & .484 (.005) & .161 (.011) & .094 (.009) & .501 (.001) & .046 (.007)\\
\midrule
RDT action attn. & .617 (.081) & .162 (.021) & .167 (.092) & .625 (.074) & .098 (.078)\\
RDT reward attn. & .451 (.008) & .220 (.014) & .072 (.016) & .496 (.005) & .016 (.007)\\
\bottomrule
\end{tabular}
\caption{Suppression inside published robust objectives (mean with sample SD in parentheses). RIQL uses three Hopper runs; RDT uses nine task--corruption units. FIR and recall use the 12\% budget; Rec@.10 fixes REC FIR at .10.}
\label{tab:riql}
\end{table}

At the 12\% budget, RIQL relative attenuation reaches REC almost twice as often as DEC. Fixing REC FIR at .10 leaves DEC recall at .046 (Table~\ref{tab:riql}), exposing the dense-corrupt samples missed when rare-clean intervention is constrained. Final-layer attenuation gives the same operating profile. MCC AUC stays near chance across the tested matching calipers while retaining large matched cohorts. Most samples have zero attenuation, so exact operating points use uniform randomization within the tied group. Appendix~\ref{sec:component-details} gives the caliper results, tie-group sizes, and fixed-recall operating point.

For RDT \citep{xu2025rdt}, we instantiate its published sequence model and Gaussian-weighted loss on each density-enriched action-corruption batch for 50,000 updates. With coefficient one, per-token squared error $\ell$ receives weight $e^{-\ell}$, so $1-e^{-\ell}$ is the implemented attenuation. We isolate this Gaussian-weighted learning component by disabling iterative repair. Reward attenuation reaches REC more often than DEC in all nine task--corruption units, and DEC recall remains low at fixed REC FIR (Table~\ref{tab:riql}). Action attenuation varies across tasks. The audit thus distinguishes the allocation of suppression across the model's action and reward losses. Appendix~\ref{sec:additional-methods} extends this comparison to complete RIQL and RDT training and measures attenuation alongside RDT's action repair.

\paragraph{Learning effects.}
IQL is trained with exponential weights, normalized to mean one, from the scaled reward residual (raw) or its rank within a frozen-support bin (conditional). Conditional weighting assigns low weights to most DEC samples and about one third of REC in every environment, whereas raw weighting preserves more REC (Table~\ref{tab:learning}). In a Bellman probe on fixed features from trained IQL, removing REC raises rare-direction leverage and rare-slice clean mean squared error (MSE) in all three environments: rare directions lose the clean transitions that cover them. DEC transitions missed by the response keep their measured target perturbations, and the probe records the resulting retained-corruption displacement of the Bellman parameters. REC intervention therefore costs coverage, whereas a DEC miss leaves corruption in the fitted regression.

\begin{table*}[!t]
\centering
\small
\begin{tabular*}{\textwidth}{@{\extracolsep{\fill}}lrrrrrr@{}}
\toprule
& \multicolumn{2}{c}{Raw weight $<.5$} & \multicolumn{2}{c}{Conditional weight $<.5$} & \multicolumn{2}{c}{After REC removal}\\
\cmidrule(lr){2-3}\cmidrule(lr){4-5}\cmidrule(lr){6-7}
Task & DEC & REC & DEC & REC & Leverage & Rare MSE\\
\midrule
HalfCheetah & 62.3\% & 8.4\% & 88.6\% & 32.7\% & +7.74\% & +3.32\%\\
Hopper & 76.8\% & 1.6\% & 95.9\% & 32.1\% & +7.19\% & +9.06\%\\
Walker2d & 76.3\% & 4.8\% & 95.6\% & 32.0\% & +9.47\% & +7.45\%\\
\bottomrule
\end{tabular*}
\caption{DEC and REC downweighting, and coverage after REC removal. Weight columns give the fraction of each cohort weighted below .5, averaged over three runs. Removal columns give percentage changes in rare-direction leverage and rare-slice clean MSE.}
\label{tab:learning}
\end{table*}

\begin{figure*}[!t]
\centering
\includegraphics[width=.94\textwidth]{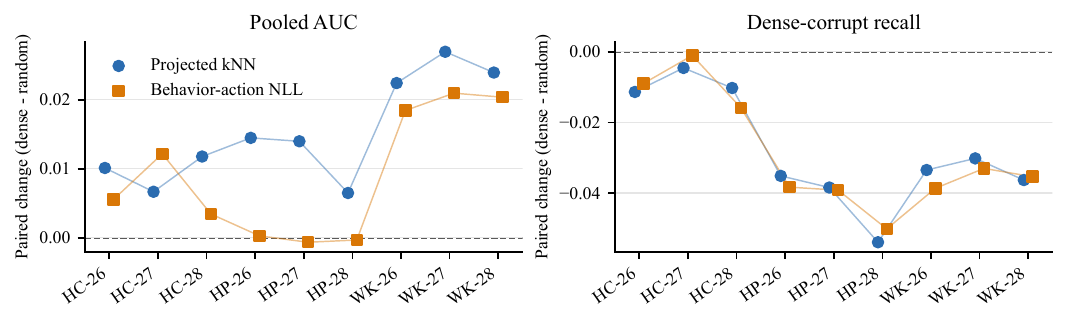}
\caption{Paired dense-minus-random placement effects after averaging detector fits within each task--corruption unit. Projected $k$NN and cross-fitted behavior-action NLL agree that DEC recall falls in all nine placements, even where their pooled-AUC changes differ. HC, HP, and WK denote HalfCheetah, Hopper, and Walker2d.}
\label{fig:clusters}
\end{figure*}

\paragraph{Support and operating-point robustness.}
Cross-fitted behavior-action NLL reproduces the pooled-AUC/DEC-recall reversal at the global 12\% budget (Appendix Table~\ref{tab:nll-support}), and both support coordinates yield lower DEC recall in all nine paired placements (Figure~\ref{fig:clusters}). Separating the REC and DEC cutoffs preserves the increase in REC intervention and the decrease in DEC recall at every tested cohort definition (Appendix Table~\ref{tab:strata}). Together with the projected-$k$NN budget sweep and fixed-FIR comparisons in Figure~\ref{fig:frontier}, these checks establish the same allocation pattern under two support estimators, every tested cohort definition, and the full tested operating range.

Strict 0.0025-caliper matching reduces support imbalance while retaining thousands of pairs, with small differences in state, reward, and trajectory position (Appendix Table~\ref{tab:balance}). Within-pair ranking remains similar across placement arms, while MCC AUC exceeds chance in both arms. The two statistics answer different questions: within-pair concordance compares samples inside the support caliper, whereas MCC AUC also includes cross-pair comparisons. Leaving out each environment in turn preserves the positive pooled-AUC and critical-error changes under arm-wise calibration. Shared and clean-frozen calibration also retain the negative DEC-recall change under each omission. Thus no single environment determines these aggregate directions; the Appendix reports the matching and leave-one-environment-out summaries. It also reports replay and navigation datasets, support and cohort sensitivity, and computational cost.

\section{What the Audit Changes}

\paragraph{Placement becomes an evaluation axis.}
Corruption rate and magnitude do not determine how a robust response is allocated over a fixed offline batch. The paired arms make placement independently controllable: every reward shift is reused, while its transition index changes. This control produces the central reversal in all nine paired task--corruption units. Under arm-wise conditional calibration, pooled AUC favors the dense-placement arm, although that arm reaches fewer DEC samples at the same global budget and at every tested REC-FIR constraint. Placement is consequently part of the benchmark specification, alongside corruption type, rate, and magnitude.

Pooled AUC still summarizes global ranking. The operating frontier adds the quantity a learner acts on: which cohorts an intervention reaches at the budget it actually spends. Reporting both shows when a ranking gain coincides with a worse allocation, as it does for dense reward placement.

\paragraph{Two mechanisms are separated.}
Under arm-wise conditional calibration, dense placement produces a two-sided error at the 12\% budget: REC intervention rises and DEC recall falls. Shared and clean-frozen calibration remove the REC increase yet retain the DEC miss, as does the raw residual. Arm-specific normalization drift therefore produces the added rare-clean cost, whereas dense placement produces the DEC miss that survives a common calibration map.

Global REC FIR and DEC recall measure threshold intervention over the full cohorts; within-pair concordance measures ranking inside the strict-caliper matched subset. Dense placement raises pooled AUC yet lowers full-cohort DEC recall at the global budget and every tested REC FIR, a reversal between pooled ranking and DEC operating-point performance. Within-pair concordance changes little between arms; similar pairwise ranking still permits shifts in threshold-region scores and full-cohort composition. MCC AUC above chance records conditional information within common support. Reporting both separates matched ranking from threshold allocation in the full batch.

\paragraph{Robust mechanisms become directly comparable.}
The audit measures attenuation relative to each sample's contribution before robust downweighting. RIQL Huber attenuation and final-layer attenuation agree on the cohort allocation. With iterative repair disabled, RDT reward Gaussian attenuation exhibits the same imbalance across all three tasks. REC FIR and DEC recall compare these component responses, while Bellman probes measure the coverage cost of REC removal in frozen-feature regression.

\paragraph{A benchmark protocol for method development.}
Frozen support turns the clean source batch into a reference coordinate for controlled corruption studies. A valid evaluation preserves the intended placement, sweeps the intervention frontier, audits published sample weights or gradient attenuation, and reports support balance alongside matched rankings. Comparing arm-wise calibration with a shared or clean-frozen map then divides a reversal into its placement and normalization-drift components. These steps give method developers a shared protocol for comparing where robust responses act, in addition to how well they rank.

Frontier dominance means suppressing at least as much dense corruption at every admissible REC FIR. The task and learner determine the policy value of this allocation. The audit guides changes to rare-clean preservation, dense-corrupt suppression, and calibration.

\section{Conclusion}

Frozen-support auditing measures intervention allocation relative to behavior support. Dense reward placement raises pooled AUC and lowers DEC recall in all nine paired task--corruption units. Calibration controls separate placement from normalization drift; Bellman probes measure coverage loss and retained target perturbations.

\bibliographystyle{abbrvnat}
\bibliography{references}

\clearpage
\appendix
\startappendixtoc
\twocolumn[{%
  \begin{center}
    {\LARGE\bfseries Appendix}
  \end{center}
  \vspace{0.4em}
  \printappendixtoc
  \vspace{1.2em}
}]

\section{Complete Experimental Specification}\label{sec:exp-spec}

\subsection{Data and Paired Placement}

Placement diagnostics use the first 100,000 transitions of the D4RL
HalfCheetah-medium-v2, Hopper-medium-v2, and Walker2d-medium-v2 datasets; the
RIQL and weighted-IQL audits use the full medium datasets. Each transition
contains a state, action, reward, next state, and terminal indicator. State and
action normalization is fitted once on the clean source batch $D^0$, and the
candidate pools and support coordinate are frozen before corruption.

The reward corruption rate, perturbation scale, cohort sizes, and
candidate-pool quantiles follow the main-paper Setup. For each placement seed,
one multiset of signed reward shifts, each with independent Gaussian noise
added, is sampled at those scales. The random arm assigns it through an
unrestricted index permutation, and the dense arm permutes the same values
within the density-enriched candidate pool. The separated-threshold analysis
varies the two cohort cutoffs without refitting responses.

Action corruption differs from reward corruption in that its perturbation
depends on the selected transition: the local donor action is chosen among the
32 nearest dense-pool states of that transition, as described in the main
paper. Dense preservation, the fraction of DEC transitions whose rarity is at
most the batch-median rarity, must be at least 0.60 in every reported cell.
Reward corruption leaves state-action pairs unchanged, so its preservation
check uses the frozen coordinate. The action-corruption check uses $k$NN rarity
refit on the corrupted state-action pairs, while cohort membership and default
matching keep the frozen coordinate. Appendix~\ref{sec:component-details} reports a control that also refits the matching
coordinate.

\subsection{Support and Cross-Fitted Responses}

Projected $k$NN concatenates standardized state and action, giving 14
dimensions for Hopper and 23 for HalfCheetah and Walker2d, and applies a seeded
Gaussian matrix orthonormalized by QR factorization. The log distance to the
21st non-self neighbor in the eight-dimensional projection is centered by its
median, scaled by its median absolute deviation, and clipped at the 1st and 99th
percentiles. Larger values denote lower support.

The diagonal-Gaussian behavior model that defines behavior-action NLL is
trained with AdamW, learning rate $3\times10^{-4}$, weight decay $10^{-4}$,
batch size 512, and ten epochs in each of three folds. The reward predictor
uses the same architecture, optimizer, and three-fold schedule with a Huber loss
of transition one; its absolute cross-fitted residual is the raw response.
Support fitting uses no corruption labels or perturbation indices.

Conditional reward responses rank residuals within ten bins of the frozen
support coordinate. The three
calibrations differ in the data that define bin edges and ranks. Arm-wise
calibration fits them separately in each observed arm, shared calibration pools
the two paired arms, and clean-frozen calibration fits the bin map and
right-continuous empirical CDF on $D^0$ and applies them without refitting.
Conditional action NLL refits the three-fold behavior model on the
action-corrupted batch and ranks within ten bins of $k$NN support refit on the
corrupted state-action pairs.

\subsection{Operating Points, Matching, and Inference}

Intervention budgets are evaluated on
$\{.01,.03,.05,.08,.10,.12,.15,.20,.25,.30\}$, and fixed REC FIR on
$\{.05,.10,.20,.25\}$. Fixed-budget, fixed-FIR, and fixed-recall operating points
all use the boundary randomization of the main paper. Greedy no-replacement
matching on normalized frozen support uses the main .02 caliper or the strict
.0025 caliper. Matching quality is summarized by pair count, the standardized mean
difference (SMD) and Kolmogorov--Smirnov (KS) distance of support, maximum
state- and action-coordinate SMD, clean-reward SMD, trajectory-position KS
distance, and support-only AUC.

Each environment uses three corruption seeds, each defining a paired
random/dense placement, and three detector-fit seeds that share that paired
realization. Detector fits are averaged within each task--corruption unit
before any interval, sign count, or bootstrap, so the nine units are the
resampling units of a 20,000-draw cluster bootstrap. Perturbation, detector,
projection, policy-training, and tie-breaking random streams use independent
seeds.

\subsection{Published-Method Component Audits}

RIQL uses five 256-unit critics, 256-unit value and policy networks, batch size
256, Adam with learning rate $3\times10^{-4}$, expectile 0.7, actor inverse
temperature 3.0, critic target quantile 0.25, and Huber transition $\beta_H=1$
for one million updates. The clipping, relative, and absolute responses follow
the main-paper definitions with $g_2(r)=r$ and
$g_H(r)=\operatorname{clip}(r,-1,1)$; the audit averages the five critics at each
of three final Hopper checkpoints. Final-layer attenuation multiplies the
absolute reduction $|g_2(r)|-|g_H(r)|$ by $\sqrt{\|h\|_2^2+1}$, where $h$ is the
critic's final hidden representation and the added one accounts for the bias.

The nine RDT component audits train on the density-enriched action-corruption
batches for 50,000 updates, with context length 20, embedding dimension 128,
three transformer layers, one attention head, and unit Gaussian coefficients for
reward and action tokens. The Gaussian attenuation $1-e^{-\ell}$ of the main
paper is evaluated separately on action and reward token losses, and iterative
repair is disabled. The complete-algorithm runs reported later use different
Huber transitions, training budgets, and corruption.

\subsection{Learning Probes}

The weighted-IQL experiment uses
\begin{equation}
w_{\rm raw}=\exp(-2.8\widetilde r),\qquad
w_{\rm cond}=\exp(-2.8q_b(r)),
\end{equation}
where $\widetilde r$ is the robustly scaled absolute cross-fitted reward
residual and $q_b(r)$ is its empirical rank divided by $n_b+1$ within
frozen-support bin $b$ of $n_b$ samples. Each weight is normalized to mean one
and applied to both actor and critic losses. Each environment uses three joint
detector/training seeds, and each IQL run uses one million updates and batch
size 256. The Bellman probe fixes the feature matrix of trained IQL and measures
leverage and mean squared error against clean targets in the rare slice and the
full batch. REC removal and DEC deletion reuse the same design matrix and
targets, so their effects are compared within one fixed Bellman regression.
Table~\ref{tab:learning} reports the results.

\section{Held-Out Operating Certificate}\label{sec:certificate}

The support-standardized bound in the main paper has a finite-sample counterpart
when the score and its calibration are fixed before an independent audit split.
For held-out REC and DEC samples of sizes $n_0,n_1$, each drawn independently
and identically distributed from its cohort distribution, define
$R_y(t)=\Pr(S\geq t\mid y)$, $J^+(S)=\sup_t\{R_1(t)-R_0(t)\}$, and its empirical
version $\widehat J^+$, where $S$ is the fixed score, $t$ its threshold, and $y=0,1$ denotes REC and DEC.

\begin{corollary}[Fixed-score certificate]\label{cor:dkw-supp}
For $\delta\in(0,1)$, with probability at least $1-\delta$,
\begin{equation}
J^+(S)\leq\widehat J^+(S)+
\sqrt{\frac{\log(2/\delta)}{2n_0}}+
\sqrt{\frac{\log(2/\delta)}{2n_1}},
\end{equation}
where $\delta$ is the failure probability and $n_0,n_1$ are the held-out cohort sizes.
Every population threshold satisfying $R_0(t)\leq\alpha$ then satisfies
\begin{multline}
R_1(t)\leq\min\!\left\{1,\alpha+\widehat J^+(S)
+\sqrt{\frac{\log(2/\delta)}{2n_0}}\right.\\
\left.{}+\sqrt{\frac{\log(2/\delta)}{2n_1}}\right\},
\end{multline}
where $\alpha$ is the allowed population REC false-intervention rate.
\end{corollary}

One-sided DKW--Massart bounds the two tail functions uniformly
\citep{massart1990tight}; subtraction and a union bound give the result. Uniformity
permits threshold selection on the audit split. For a boundary tie, the exact
budget rule is the convex combination
$\phi_{t,\rho}(s)=\mathbf 1\{s>t\}+\rho\mathbf 1\{s=t\}$, where $s$ is a score value and $\rho\in[0,1]$ is the boundary selection probability.

\section{Support, Matching, and Cohort Results}\label{sec:support-results}

\subsection{Strict Matching Balance}

The strict .0025-caliper audit forms 2,863 REC--DEC pairs per dense reward arm
on average, retaining 35.8\% of REC and 23.9\% of DEC. Matching removes most of
the support imbalance, and state, clean action, clean reward, and trajectory
position stay close on average; state, clean reward, and trajectory position
also stay close in the least balanced unit (Table~\ref{tab:balance}).

\begin{table}[!h]
\centering
\small
\setlength{\tabcolsep}{1.6mm}
\begin{tabular}{@{}lrrr@{}}
\toprule
& & \multicolumn{2}{c}{After matching}\\
\cmidrule(l){3-4}
Diagnostic & Before & Mean & Worst unit\\
\midrule
Support $|\mathrm{SMD}|$ & 1.885 & .060 & --\\
Support KS & .769 & .034 & --\\
State max-$|\mathrm{SMD}|$ & -- & .049 & .075\\
Action max-$|\mathrm{SMD}|$ & -- & .036 & --\\
Clean-reward $|\mathrm{SMD}|$ & -- & .021 & .042\\
Trajectory-position KS & -- & .025 & .045\\
\bottomrule
\end{tabular}
\caption{Covariate balance of strict .0025-caliper matching over the nine dense
reward-placement units. Before and Mean average over units; Worst unit is the
largest value among the nine units. State and action entries take the maximum
across coordinates within each unit. Dashes mark entries not reported.}
\label{tab:balance}
\end{table}

The two ranking statistics computed on these pairs answer different questions.
Within-pair concordance compares the REC and DEC member of each matched pair
and changes by $-.009$ from the random to the dense arm. MCC AUC also compares
samples across pairs and is .717 in the dense arm and .720 in the random arm,
above chance in both.

\subsection{Separated Cohort Cutoffs}

The separated-threshold analysis draws REC from clean transitions above a high
rarity quantile and DEC from corrupted transitions below a low quantile, holding
the conditional reward residual and its interventions fixed. With the response
fixed, the REC cutoff alone determines $\Delta$FIR and the DEC cutoff alone
determines $\Delta$recall, so Table~\ref{tab:strata} lists each margin once.
Moving either cutoff further into its tail strengthens the corresponding change,
and critical error rises under all nine cutoff combinations. Each of the nine
task--corruption units has a positive critical-error change at every cohort
definition.

\begin{table}[!h]
\centering
\small
\setlength{\tabcolsep}{2.4mm}
\begin{tabular}{@{}lrrr@{}}
\toprule
REC cutoff $q$ & .70 & .75 & .80\\
$\Delta$FIR & +.0202 & +.0210 & +.0230\\
\midrule
DEC cutoff $q$ & .20 & .25 & .30\\
$\Delta$Recall & $-$.0462 & $-$.0431 & $-$.0408\\
\midrule
$\Delta E_{\mathrm{crit}}$, nine pairs & \multicolumn{3}{r}{+.0610 to +.0692}\\
\bottomrule
\end{tabular}
\caption{Dense-minus-random changes at the global 12\% budget on the
probability scale across separated cohort cutoffs, averaged over the nine
task--corruption units. REC $q$ and DEC
$q$ are quantiles of the frozen rarity coordinate (larger values denote lower
support); REC is drawn from clean transitions above its cutoff and DEC from
corrupted transitions below its cutoff. $\Delta E_{\mathrm{crit}}=\Delta
\mathrm{FIR}-\Delta\mathrm{Recall}$; the last row gives its range over the nine
REC--DEC cutoff pairs.}
\label{tab:strata}
\end{table}

\subsection{Behavior-Likelihood Support}

With cross-fitted behavior-action NLL as the frozen support coordinate, dense
reward placement raises pooled AUC, lowers DEC recall, and raises critical
error, and the 95\% intervals of all three changes exclude zero
(Table~\ref{tab:nll-support}).

\begin{table}[!h]
\centering
\small
\setlength{\tabcolsep}{1.7mm}
\begin{tabular}{@{}lr@{}}
\toprule
Metric & $\Delta$ ($\pm$95\% CI)\\
\midrule
Pooled AUC & +.009 ($\pm$.007)\\
REC FIR & +.014 ($\pm$.007)\\
DEC recall & $-$.029 ($\pm$.013)\\
MCC AUC & $-$.007 ($\pm$.005)\\
Within-pair concordance & $-$.010 ($\pm$.006)\\
Critical error & +.043 ($\pm$.019)\\
\bottomrule
\end{tabular}
\caption{Placement effects with behavior-action NLL support. Values are dense
minus random on the probability scale. FIR, recall, and critical error use the
global 12\% budget. Parentheses give paired 95\% $t$-interval half-widths over
nine paired task--corruption units after averaging three detector fits within each unit.}
\label{tab:nll-support}
\end{table}

\subsection{Environment Omission}

Omitting one environment at a time and averaging the six remaining
task--corruption units preserves the direction of the arm-wise result at the
global 12\% budget. Across the three omissions, dense placement raises pooled AUC
by .0106--.0180 and critical error by .0273--.0523 on the probability scale.
Shared and clean-frozen calibration retain negative DEC-recall differences under
every omission, so the DEC miss that survives a common calibration map is not
carried by a single environment.

\section{Published-Method and Action-Corruption Detail}
\label{sec:component-details}

Table~\ref{tab:task-detail} resolves the action-corruption and RDT component
results by task. Under action corruption, dense placement lowers DEC recall in
each task and raises critical error by .0139 at the global 12\% budget, with the
same direction in all nine paired task--corruption units.

\begin{table}[!h]
\centering
\small
\setlength{\tabcolsep}{1.4mm}
\begin{tabular}{@{}lrrrr@{}}
\toprule
& Action & \multicolumn{2}{c}{RDT reward} & RDT action\\
\cmidrule(lr){3-4}
Task & $\Delta$Rec. & FIR & Rec. & Rec.\\
\midrule
HalfCheetah & $-$.0145 & .227 & .053 & .288\\
Hopper & $-$.0045 & .230 & .086 & .086\\
Walker2d & $-$.0236 & .204 & .077 & .128\\
\bottomrule
\end{tabular}
\caption{Task-level rates at the global 12\% budget on the probability scale.
Action $\Delta$Rec. is the dense-minus-random change in DEC recall under action
corruption. The RDT columns give absolute REC FIR and DEC recall of the reward
channel and DEC recall of the action channel of Gaussian attenuation, with
iterative repair disabled.}
\label{tab:task-detail}
\end{table}

\paragraph{Corrupted-batch support.}
This control refits the matching coordinate on the observed action-corrupted
batch and repeats support-caliper matching, while the benchmark cohorts,
corruption labels, and fitted response stay fixed. The refitted coordinate
correlates .997 with the frozen coordinate, with mean absolute error .0288 on
corrupted transitions. Matching retains 3,725 dense-arm and 3,174 random-arm
pairs on average and passes every protocol gate. Dense/random MCC AUC is
$.556/.557$, and within-pair concordance is $.557/.560$.

\paragraph{RDT operating points.}
Table~\ref{tab:riql} reports RDT reward-channel DEC recall at REC FIR .10
and its MCC AUC. The fixed-recall operating point gives the cost from the REC
side: reaching DEC recall .50 requires REC FIR $.633\pm.029$ (mean $\pm$ sample
SD over nine task--corruption units). Matched-support pair concordance is
$.494\pm.006$, in line with the near-chance MCC AUC. The action-channel task
means in Table~\ref{tab:task-detail} average to the .167 recall of the main
paper, with HalfCheetah well above the other two tasks.

\paragraph{RIQL operating points and matching.}
For RIQL relative attenuation, reaching DEC recall .50 requires REC FIR
$.537\pm.010$ (mean $\pm$ sample SD over three Hopper runs). The largest
zero-valued tie group contains 89.9\%--91.7\% of samples across runs, and
boundary randomization assigns equal selection probability within it. MCC AUC
and within-pair concordance stay between .500 and .503 at every tested caliper
(Table~\ref{tab:riql-calipers}). Pair counts are identical across training seeds
because the dataset and support coordinate are fixed.

\begin{table}[!ht]
\centering
\small
\begin{tabular}{@{}rrrr@{}}
\toprule
Caliper & Pairs & MCC AUC & Pair concordance\\
\midrule
.0025 & 28,347 & .5019 (.0008) & .5019 (.0009)\\
.005 & 29,228 & .5021 (.0007) & .5021 (.0012)\\
.01 & 31,067 & .5020 (.0003) & .5020 (.0002)\\
.02 & 34,802 & .5005 (.0008) & .5006 (.0009)\\
\bottomrule
\end{tabular}
\caption{RIQL Huber relative attenuation after support-caliper matching.
Ranking entries are means with sample SD in parentheses over three training
seeds.}
\label{tab:riql-calipers}
\end{table}

\section{Complete Algorithms and Repair}
\label{sec:additional-methods}

Complete RIQL and RDT are trained with their native mechanisms on Hopper and
Walker2d to separate attenuation from data repair. Gaussian noise of one action
standard deviation is added to 12\% of actions, which are then clipped to
$[-1,1]$; each placement uses three paired seeds. These runs differ from the
component audits in Table~\ref{tab:riql}. Complete RIQL trains for one
million updates on action rather than reward corruption, with Huber transition
$\beta_H=100$ on Hopper and $\beta_H=4$ on Walker2d instead of $\beta_H=1$; its
attenuation is the relative TD-gradient reduction averaged over five critics.
Complete RDT trains for 100,000 rather than 50,000 updates, with iterative repair
switched on or off over shared data, perturbations, and training seeds. Its
attenuation is $1-\exp(-\ell_a)$, where $\ell_a$ is the mean squared error across
action coordinates against the current training target. The repair
configuration is held fixed from RDT's medium-replay setting.

Table~\ref{tab:additional-methods} reports each algorithm's native attenuation
and return. RIQL attenuation is zero to three decimals on Hopper and is larger on
REC than on DEC on Walker2d. RDT action-channel attenuation is larger on DEC than
on REC in every task--placement cell, and enabling repair lowers DEC attenuation
in each cell. The audit thus identifies which mechanism acts on which cohort
within each trained algorithm.

\begin{table*}[!t]
\centering
\begin{tabular}{@{}lllrrr@{}}
\toprule
Task & Placement & Algorithm & Return (SD) & REC attenuation & DEC attenuation\\
\midrule
Hopper & Random & RIQL & 51.50 (8.13) & 0.000 & 0.000\\
Hopper & Dense & RIQL & 51.94 (12.22) & 0.000 & 0.000\\
Walker2d & Random & RIQL & 75.50 (3.39) & 0.119 & 0.061\\
Walker2d & Dense & RIQL & 78.92 (0.92) & 0.119 & 0.045\\
\midrule
Hopper & Random & RDT, repair off & 54.59 (0.70) & 0.039 & 0.152\\
Hopper & Random & RDT, repair on & 56.92 (2.80) & 0.038 & 0.118\\
Hopper & Dense & RDT, repair off & 54.39 (1.96) & 0.039 & 0.150\\
Hopper & Dense & RDT, repair on & 53.63 (3.51) & 0.039 & 0.116\\
Walker2d & Random & RDT, repair off & 65.32 (4.51) & 0.021 & 0.110\\
Walker2d & Random & RDT, repair on & 65.72 (3.69) & 0.020 & 0.094\\
Walker2d & Dense & RDT, repair off & 62.65 (1.49) & 0.021 & 0.106\\
Walker2d & Dense & RDT, repair on & 64.29 (4.33) & 0.021 & 0.092\\
\bottomrule
\end{tabular}
\caption{Complete-algorithm audit. Returns are D4RL normalized scores,
averaged over the last five fixed checkpoints, with ten evaluation episodes
per checkpoint. Parentheses give the sample SD over three training seeds.
Attenuation columns are cohort means of RIQL Huber gradient attenuation
and RDT action-channel Gaussian attenuation.}
\label{tab:additional-methods}
\end{table*}

Attenuation is measured against the current training targets, whereas repair
error is measured against the clean actions with the original cohort labels.
The second measurement therefore distinguishes repaired corrupt transitions from
corrupt transitions that receive little attenuation. Repair lowers DEC action
error in every task--placement cell, with 95\% intervals excluding zero, and
modifies about 1\% of clean REC actions (Table~\ref{tab:additional-repair}).

\begin{table*}[!t]
\centering
\begin{tabular}{@{}llrcrr@{}}
\toprule
Task & Placement & \shortstack{Initial\\DEC MSE} & $\Delta$ DEC MSE ($\pm$95\% CI) & \shortstack{REC\\MSE} & \shortstack{REC changed\\(\%)}\\
\midrule
Hopper & Random & 0.2339 & $-0.0441$ ($\pm 0.0054$) & 0.0067 & 1.07\\
Hopper & Dense & 0.2350 & $-0.0441$ ($\pm 0.0047$) & 0.0065 & 0.95\\
Walker2d & Random & 0.2059 & $-0.0249$ ($\pm 0.0010$) & 0.0034 & 0.95\\
Walker2d & Dense & 0.2059 & $-0.0247$ ($\pm 0.0012$) & 0.0033 & 1.04\\
\bottomrule
\end{tabular}
\caption{RDT repair on versus off, with MSE against clean actions. Initial DEC
MSE is the repair-off value; $\Delta$ is repair-on minus repair-off, so their sum
is the DEC MSE after repair. Parentheses give paired 95\% $t$-interval half-widths over three
seeds. REC MSE and REC changed give the magnitude and the percentage of clean
REC actions modified by repair; repair-off leaves REC actions unchanged.}
\label{tab:additional-repair}
\end{table*}

\section{Replay and Navigation Datasets}
\label{sec:additional-datasets}

The paired placement protocol is applied to Walker2d-medium-replay-v2 and the
sparse- and dense-reward Maze2D-umaze datasets with arm-wise conditional
calibration, three paired corruption seeds, and 100,000 evaluation transitions.
Support standardization and projection are fitted on a separate clean
development batch and then frozen, and the same perturbation values are reused
between placement arms. At a 12\% corruption rate, Maze rewards receive balanced
additive shifts of $\pm1$, and replay rewards receive shifts of $\pm0.1$
development-reward standard deviations.

Dense placement lowers DEC recall in all three datasets, both at the 12\% budget
and at REC FIR .10, with every 95\% interval excluding zero
(Table~\ref{tab:additional-datasets}). On replay data, mean pooled AUC rises
while DEC recall falls, reproducing the D4RL locomotion reversal. On both Maze
reward variants, pooled AUC and DEC recall decrease together.

\begin{table*}[!t]
\centering
\begin{tabular}{@{}lccc@{}}
\toprule
Dataset & $\Delta$ AUC ($\pm$95\% CI) & \shortstack{$\Delta$ DEC at 12\%\\($\pm$95\% CI)} & \shortstack{$\Delta$ DEC at FIR $.10$\\($\pm$95\% CI)}\\
\midrule
Walker2d medium-replay & $0.50$ ($\pm 0.59$) & $-3.04$ ($\pm 0.19$) & $-5.04$ ($\pm 1.62$)\\
Maze2D sparse reward & $-2.05$ ($\pm 0.03$) & $-18.19$ ($\pm 0.91$) & $-2.95$ ($\pm 1.42$)\\
Maze2D dense reward & $-2.05$ ($\pm 0.03$) & $-18.22$ ($\pm 0.78$) & $-3.25$ ($\pm 1.40$)\\
\bottomrule
\end{tabular}
\caption{Dense-minus-random placement differences in percentage points
under arm-wise conditional calibration. Parentheses give paired 95\% $t$-interval
half-widths over three corruption seeds per dataset.}
\label{tab:additional-datasets}
\end{table*}

\section{Support and Cohort Sensitivity}
\label{sec:additional-support}

\paragraph{Support coordinates and cohort cutoffs.}
The support sweep varies the non-self neighbor from the 21st to the 11th or
41st, the projection dimension from eight to four or twelve, and the projection
seed to two further values, giving seven support settings. One comparison
rebuilds corruption placement and refits responses under each coordinate; the
other holds corruption and response scores fixed and changes only cohort
membership. The cutoff sweep keeps support and response scores fixed and crosses
REC quantiles $.45,.50,.55,.60,.65$ with DEC quantiles $.65,.70,.75,.80,.85$,
evaluating both an 8,000-sample REC cohort and all eligible clean candidates.
The two sweeps separate sensitivity to fitting and placement from sensitivity
to which transitions are evaluated. Each configuration averages three tasks and
three paired placement seeds. Under the arm-wise calibration of the headline
result, every configuration mean of the DEC-recall difference is negative
(Table~\ref{tab:additional-sensitivity}).

\begin{table*}[!t]
\centering
\begin{tabular}{@{}lrr@{}}
\toprule
Comparison & $\Delta$ DEC at FIR $.10$ & $\Delta$ DEC at 12\%\\
\midrule
Rebuild placement and refit & $[-5.31,-3.91]$ & $[-2.96,-2.60]$\\
Fixed scores, rebuild cohorts & $[-5.26,-2.20]$ & $[-2.60,-1.19]$\\
25 cutoff pairs, 8,000 REC & $[-7.38,-2.63]$ & $[-3.32,-1.27]$\\
25 cutoff pairs, all eligible REC & $[-7.18,-2.65]$ & $[-3.32,-1.27]$\\
\bottomrule
\end{tabular}
\caption{Ranges of configuration-mean DEC-recall differences in percentage
points under arm-wise calibration. Brackets give the minimum and maximum
configuration mean across seven support settings or 25 cutoff pairs; they are
not confidence intervals. At a fixed global budget, changing the REC cutoff does
not change DEC recall.}
\label{tab:additional-sensitivity}
\end{table*}

\paragraph{Known support.}
Gaussian mixtures and disconnected slabs provide joint and conditional density
references at observed dimensions 8, 32, and 128, with either eight intrinsic
dimensions or full-dimensional variation. Each condition uses five data seeds and
separate fitting and evaluation batches of 100,000 samples. Projected $k$NN is
compared with joint density, defined on the intrinsic space for embedded
distributions, and behavior NLL is compared with conditional action density.
Each response is held fixed while estimated and reference cohorts are compared.
The responses are the raw residual, the residual conditioned on joint or
behavior support, and a support-penalty score that adds half the projected-$k$NN
rarity percentile to the residual percentile.

Against the joint-density reference, the residual responses have lower
cohort-rate bias than the support-penalty response
(Table~\ref{tab:additional-known}). Because every sample keeps its response and
intervention, replacing reference cohorts with estimated cohorts changes only
which transitions enter each cohort average, so the bias is set by the
transitions whose membership changes and by the interventions they receive. The
same support estimator therefore yields different cohort-rate biases under
different responses.

\begin{table*}[!t]
\centering
\begin{tabular}{@{}llrr@{}}
\toprule
Density target & Response & \shortstack{Max. abs. mean bias\\REC FIR (pp)} & \shortstack{Max. abs. mean bias\\DEC recall (pp)}\\
\midrule
Joint & Raw residual & 0.49 & 0.14\\
 & Joint-support conditional residual & 0.67 & 1.28\\
 & Behavior-support conditional residual & 0.50 & 0.25\\
 & Support penalty & 8.09 & 10.46\\
\midrule
Conditional action & Raw residual & 1.13 & 0.31\\
 & Joint-support conditional residual & 1.12 & 0.21\\
 & Behavior-support conditional residual & 0.64 & 1.49\\
 & Support penalty & 0.82 & 1.71\\
\bottomrule
\end{tabular}
\caption{Known-support validation at a 12\% intervention budget. Bias is the
five-seed mean estimated-cohort minus reference-cohort rate for one condition.
Entries are the largest absolute values of those means across conditions, in
percentage points.}
\label{tab:additional-known}
\end{table*}

\section{Computational Cost}
\label{sec:additional-runtime}

Timing uses nested Hopper subsets of 100,000, 300,000, and one million distinct
transitions, four or eight CPU cores, and an NVIDIA GeForce RTX 4090 GPU. Each
pipeline runs in a separate process, with three repetitions and rotating
execution order. Raw pooled evaluation fits residuals and computes AUC.
Same-score pooled evaluation also estimates support and calibrates responses.
The full audit adds cohort and matching metrics to those scores, and cached
evaluation computes them from stored support and response scores.

Most of the full-audit time is spent on the support and response estimates it
shares with same-score pooled evaluation. In all six configurations, the median
full-audit time exceeds the median same-score pooled time by less than 3\% of
the latter (Table~\ref{tab:additional-runtime}). Over the six configurations,
the full audit has median sampled peak process RSS of 1.10--1.34 GiB and median
peak allocated GPU memory of 0.10--0.44 GiB, both increasing with $N$.

\begin{table*}[!t]
\centering
\begin{tabular}{@{}rrrrrr@{}}
\toprule
$N$ & CPU cores & Raw pooled & Same-score pooled & Full audit [min,max] & Cached audit\\
\midrule
100k & 4 & 15.53 & 17.34 & $17.70\;[17.60,17.84]$ & 0.33\\
100k & 8 & 15.97 & 16.95 & $17.12\;[16.91,17.16]$ & 0.32\\
300k & 4 & 44.47 & 49.28 & $50.57\;[50.33,50.83]$ & 1.08\\
300k & 8 & 44.54 & 47.55 & $48.47\;[48.28,48.92]$ & 1.09\\
1M & 4 & 145.66 & 163.30 & $167.14\;[165.41,167.28]$ & 2.44\\
1M & 8 & 145.22 & 156.19 & $157.06\;[156.45,159.37]$ & 2.53\\
\bottomrule
\end{tabular}
\caption{Median time in seconds over three repetitions. Brackets give the
full-audit minimum and maximum. Timing includes data reading, fitting, and
metric computation; common benchmark construction, process startup, CUDA
warm-up, cache writing, and policy training are excluded. Operating-system file
caches are retained.}
\label{tab:additional-runtime}
\end{table*}

\clearpage

\section{Software and Hardware}\label{sec:software}

The experiments reported in the main paper used Ubuntu 20.04, Python 3.11.15,
PyTorch 2.7.1, CUDA 12.8, and one NVIDIA GeForce RTX 4090.

The accompanying code is provided under the MIT License. External D4RL data and
published-method dependencies retain their own licenses and are not
redistributed.

\end{document}